\documentclass{article}

\usepackage{microtype}
\usepackage{graphicx}
\usepackage{subcaption}
\usepackage{booktabs} % for professional tables

\usepackage{hyperref}

\usepackage[preprint]{icml2027}

\usepackage{amsmath}
\usepackage{amssymb}
\usepackage{mathtools}
\usepackage{amsthm}

\usepackage[capitalize,noabbrev]{cleveref}

\usepackage{booktabs}
\usepackage{multirow}
\usepackage{graphicx}
\usepackage{xcolor}
\usepackage{mathtools}
\usepackage{array} % 用于更好的列控制
\usepackage{tikz}
\usetikzlibrary{arrows.meta,positioning,fit,calc,backgrounds,shapes.geometric}
\usepackage{xfp}  % 提供 \fpeval，支持高精度浮点运算

\usepackage{amsmath,amssymb,bm}
\providecommand{\vect}[1]{\bm{#1}}

\newcommand{\best}[1]{\colorbox{lightred}{\textbf{#1}}}
\newcommand{\second}[1]{\colorbox{orange}{\underline{#1}}}
\newcommand{\method}[1]{L4Re}

\usepackage{bm}
\usepackage[table]{xcolor}
\definecolor{lightred}{rgb}{1, 0.4, 0.4}
\definecolor{cvprblue}{rgb}{0.21,0.49,0.74}

\newcommand{\bestpsnr}{27.31}

\newcommand{\bestlpips}{0.058}

\definecolor{oursBlue}{HTML}{476BA8}   % 皇室蓝 (Ours)
\definecolor{mlpRed}{HTML}{A23D42}     % 砖红色 (MLP)
\definecolor{globalGreen}{HTML}{51A667}% 鼠尾草绿 (Global)
\definecolor{gtGrey}{HTML}{333333}     % 深灰 (GT)
\definecolor{auxGrey}{HTML}{B0B0B0}    % 辅助线灰

\theoremstyle{plain}

\theoremstyle{definition}

\theoremstyle{remark}

\usepackage[textsize=tiny]{todonotes}

\begin{document}

\twocolumn[
  \icmltitle{L4Re:Low-Rank Motion Fields for Pose-Free Reconstruction of Editable 4D Gaussian Assets}

  % It is OKAY to include author information, even for blind submissions: the
  % style file will automatically remove it for you unless you've provided
  % the [accepted] option to the icml2027 package.

  % List of affiliations: The first argument should be a (short) identifier you
  % will use later to specify author affiliations Academic affiliations
  % should list Department, University, City, Region, Country Industry
  % affiliations should list Company, City, Region, Country

  % You can specify symbols, otherwise they are numbered in order. Ideally, you
  % should not use this facility. Affiliations will be numbered in order of
  % appearance and this is the preferred way.
  \icmlsetsymbol{equal}{*}

  \begin{icmlauthorlist}
    \icmlauthor{Bingbing Hu}{xmu}
    % \icmlauthor{Junfeng Yao}{xmu}
    % \icmlauthor{Firstname3 Lastname3}{comp}
    % \icmlauthor{Firstname4 Lastname4}{sch}
    % \icmlauthor{Firstname5 Lastname5}{yyy}
    % \icmlauthor{Firstname6 Lastname6}{sch,yyy,comp}
    % \icmlauthor{Firstname7 Lastname7}{comp}
    % %\icmlauthor{}{sch}
    % \icmlauthor{Firstname8 Lastname8}{sch}
    % \icmlauthor{Firstname8 Lastname8}{yyy,comp}
    %\icmlauthor{}{sch}
    %\icmlauthor{}{sch}
  \end{icmlauthorlist}

  \icmlaffiliation{xmu}{Xiamen University, Xiamen, China}
  % \icmlaffiliation{comp} Key Laboratory of Digital Protection and Intelligent Processing of \\ Intangible Cultural Heritage of Fujian and Taiwan Ministry of Culture and Tourism, Xiamen, China}
  % \icmlaffiliation{sch}{School of ZZZ, Institute of WWW, Location, Country}

  \icmlcorrespondingauthor{Firstname1 Lastname1}{first1.last1@xxx.edu}
  \icmlcorrespondingauthor{Firstname2 Lastname2}{first2.last2@www.uk}

  % You may provide any keywords that you find helpful for describing your
  % paper; these are used to populate the "keywords" metadata in the PDF but
  % will not be shown in the document
  \icmlkeywords{Machine Learning, ICML}

  \vskip 0.3in
]

% this must go after the closing bracket ] following \twocolumn[ ...

% This command actually creates the footnote in the first column listing the
% affiliations and the copyright notice. The command takes one argument, which
% is text to display at the start of the footnote. The \icmlEqualContribution
% command is standard text for equal contribution. Remove it (just {}) if you
% do not need this facility.

% Use ONE of the following lines. DO NOT remove the command.
% If you have no special notice, KEEP empty braces:
\printAffiliationsAndNotice{}  % no special notice (required even if empty)
% Or, if applicable, use the standard equal contribution text:
% \printAffiliationsAndNotice{\icmlEqualContribution}

% \begin{abstract}
%   This document provides a basic paper template and submission guidelines.
%   Abstracts must be a single paragraph, ideally between 4--6 sentences long.
%   Gross violations will trigger corrections at the camera-ready phase.
% \end{abstract}

% \section{Electronic Submission}

% \maketitle

\begin{abstract}
Reconstructing renderable 4D scenes from videos with unknown camera poses is challenging because camera ego-motion and non-rigid deformation often compete to explain the same image-space variations, causing interference between pose estimation and deformation modeling. Existing methods commonly rely on per-Gaussian trajectories, local control points, or predefined temporal functions such as Fourier and polynomial bases. However, these representations either overlook motion correlations across scene primitives or impose restrictive assumptions on motion patterns, while real scenes often contain mixtures of periodic, non-periodic, transient, and locally varying dynamics.
We observe that dynamic scenes typically exhibit globally correlated yet locally modulated motion: points on the same object or deforming region share common temporal patterns but respond with different magnitudes and directions. Based on this observation, we propose \method{}, a pose-free dynamic Gaussian reconstruction framework with an SVD-initialized low-rank motion field. Each Gaussian trajectory is represented by a shared mean motion and a compact set of global temporal bases. This global--local factorization captures correlated motion while preserving local variation, leading to coherent reconstruction.
The resulting structured 4D Gaussian asset also supports non-destructive editing without modifying the original checkpoint. Experiments demonstrate the effectiveness of the proposed motion representation in rendering quality, rank-dependent capacity, and editing flexibility.
\end{abstract}
\section{Introduction}
High-fidelity dynamic scene reconstruction aims to recover a renderable 4D representation from videos or multi-view captures~\cite{ wu20244d,yang2024deformable,hu2025learnable,2025corrMVGSR}. Recent dynamic Gaussian splatting methods have achieved impressive progress by augmenting 3D Gaussian primitives with time-dependent motion and appearance~\cite{li2024spacetime,splinegs_24cvpr,huang2024sc,hu2025learnable,2025nips4D3R}. To model temporal motion, existing methods typically assign each Gaussian a dense trajectory, deformation control, or temporal offset, sometimes parameterized using predefined Fourier or polynomial bases~\cite{li2024spacetime,lin2024gaussianflow}. Despite their effectiveness, these formulations either model \textit{Gaussian trajectories largely independently} or constrain them with \textit{fixed-form temporal functions}. Consequently, they provide limited mechanisms for discovering and exploiting motion patterns shared across different scene primitives, while predefined bases may struggle to capture the non-periodic and heterogeneous dynamics commonly observed in real-world scenes.

\begin{figure}
    \centering
    \includegraphics[width=\linewidth]{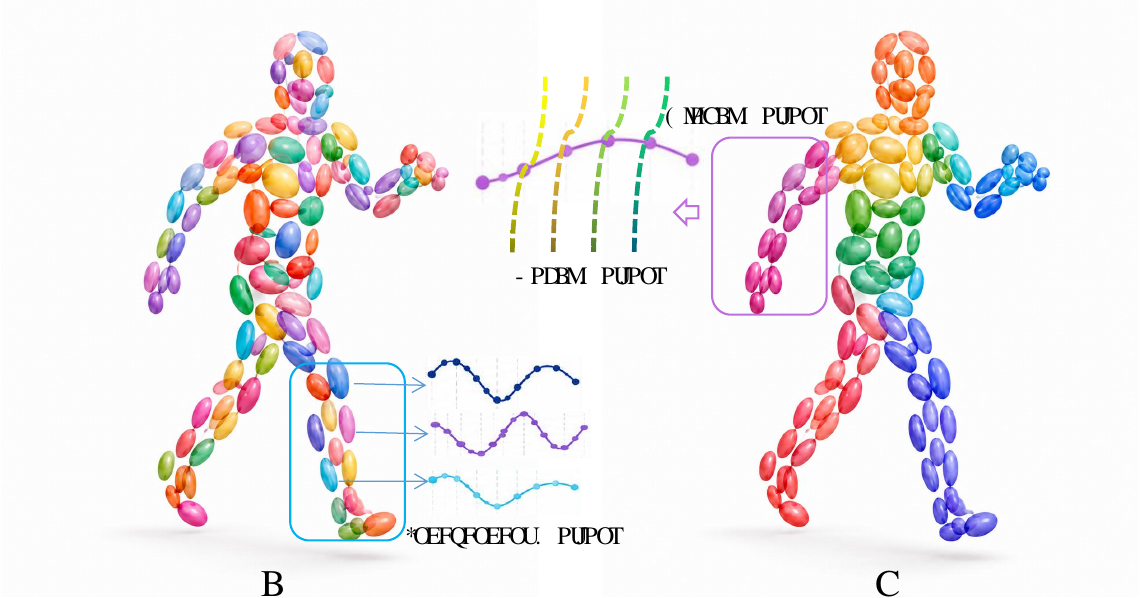}
    \caption{\textbf{Illustration of dynamic Gaussian motion field modeling.} (a) Independent modeling assigns a separate temporal motion to each Gaussian, overlooking motion correlations among scene primitives. (b) Our method represents scene dynamics using shared global motion bases and Gaussian-specific local coefficients, capturing correlated motion while preserving local flexibility.}
    \label{fig:teaser}
\end{figure}

Real dynamic scenes, however, often exhibit substantial motion correlation across spatially related primitives~\cite{MoSca,Ex4DGS,li2024st}. Gaussians belonging to the same rigid object, articulated body part, cloth region, or foreground structure tend to follow common temporal motion patterns~\cite{huang2024sc,hu2025learnable}. Meanwhile, individual Gaussians may respond to these shared patterns with different magnitudes and directions, as shown in Figure~\ref{fig:teaser}. To be specific, a moving object may exhibit a dominant global translation accompanied by stronger local deformation near its boundary, while a human body may follow an overall motion trend with distinct modulations at different limbs. These observations suggest that scene dynamics can be more naturally modeled through a \textbf{global--local factorization}: a compact set of global temporal modes captures shared motion patterns, while Gaussian-specific coefficients determine how individual primitives participate in these modes.

Motivated by this observation, we propose a low-rank motion field for dynamic Gaussian reconstruction. For a dynamic Gaussian with canonical center \(x_i^0\), we represent its time-varying position as
\begin{equation}
    x_i(t)=x_i^0+s\left(\mu(t)+\sum_{k=1}^{r}\alpha_{ik}b_k(t)\right),
    \label{eq:postion}
\end{equation}
where \(\mu(t)\) denotes the shared mean motion, \(b_k(t)\) are learned global temporal motion bases, and \(\alpha_{ik}\) are Gaussian-specific coefficients that modulate the contribution of each basis. The rank \(r\) determines the number of shared motion modes and therefore controls the expressive capacity of the motion field. By coupling Gaussians through learned temporal bases while retaining primitive-level flexibility through local coefficients, our representation captures correlated scene dynamics without requiring independent dense trajectories for every Gaussian.

Our method integrates the proposed motion field into a standard dynamic Gaussian reconstruction pipeline~\cite{wu20244d,yang2024deformable,bae2024per}. A warm-up stage first produces initial Gaussian trajectories, which are subsequently used to initialize the shared temporal motion bases and Gaussian-specific coefficients. During joint optimization, the center of each dynamic Gaussian is evaluated from the low-rank motion field at the corresponding timestamp and directly passed to the Gaussian rasterizer. Therefore, our method retains the original rendering pipeline and replaces only its motion parameterization. The shared motion bases and local coefficients are jointly optimized with the remaining Gaussian properties, camera poses, and reconstruction objectives.
While our primary goal is to improve dynamic reconstruction through structured motion coupling, the resulting explicit 4D Gaussian representation also naturally supports scene editing. To exploit this property, we introduce a non-destructive sidecar editing layer that operates on selected Gaussian subsets at rendering time. It supports appearance modification, visibility control, rigid transformation, scaling, duplication, and keyframed motion residuals without retraining the model or modifying the original checkpoint. We regard this editability as a practical benefit of the proposed structured and explicit motion representation.

Our main contributions are summarized as follows:
\begin{itemize}
    \item We present a pose-free dynamic Gaussian reconstruction framework that produces high-fidelity novel-view renderings together with an explicit and editable 4D scene representation.

    \item We propose a trajectory-initialized low-rank motion field that factorizes Gaussian dynamics into a shared mean motion, a compact set of global temporal motion bases, and Gaussian-specific participation coefficients. 
    The resulting representation captures correlated scene dynamics while retaining continuous and locally flexible Gaussian trajectories.

    \item Building upon the explicit low-rank motion field, we develop a non-destructive sidecar editing mechanism that supports appearance, visibility, geometric, and keyframe-based motion editing without retraining or modifying the original reconstruction checkpoint.
\end{itemize}

\begin{figure*}[t]
  \centering
  \includegraphics[width=0.95\textwidth] {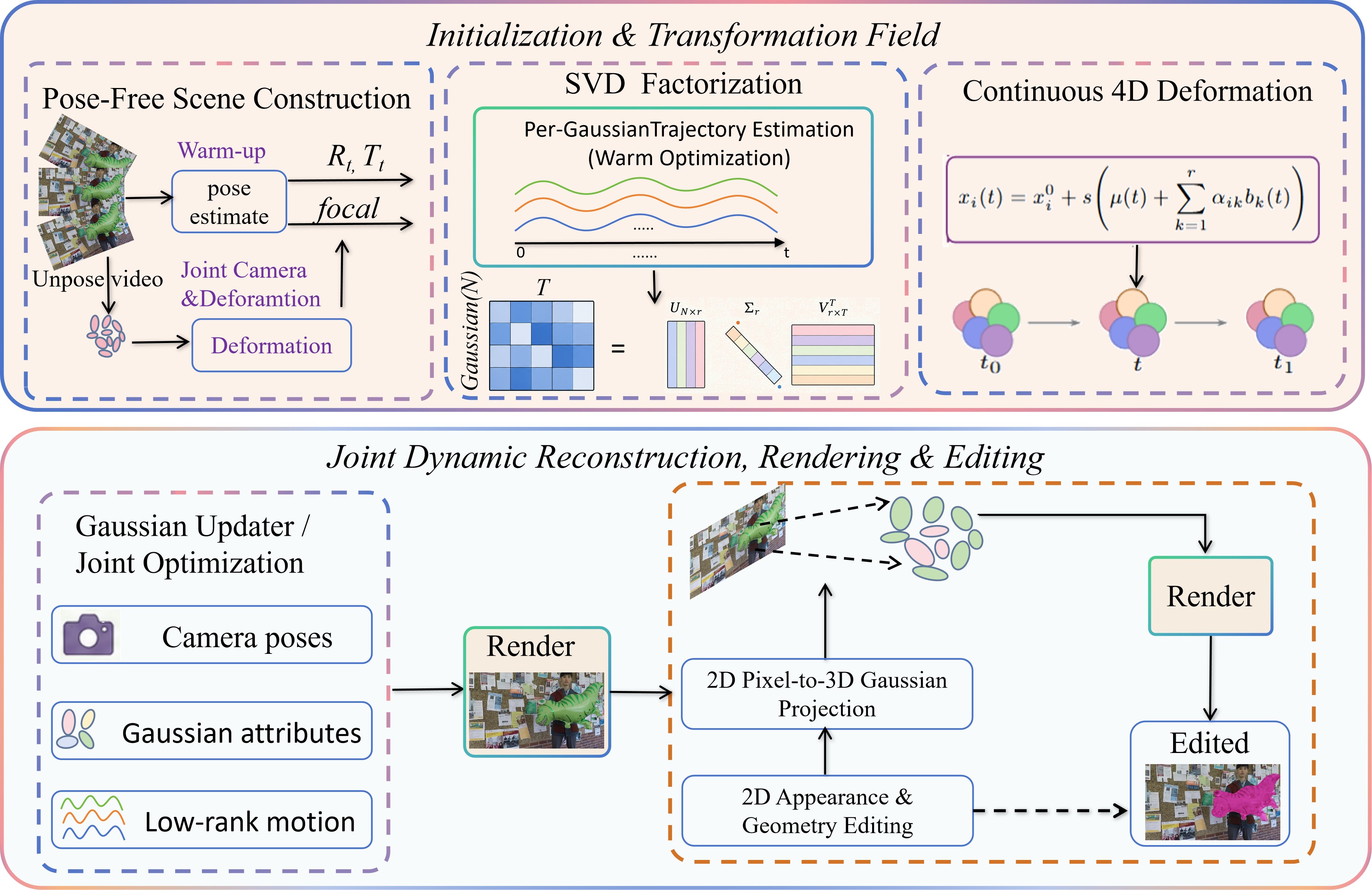} %
  \caption{\textbf{Overview of the proposed framework.}
Given an unposed video, we first perform camera warm-up to estimate the camera poses and focal length, followed by joint optimization of the camera parameters and deformation field. The estimated per-Gaussian trajectories are factorized via SVD into a shared mean motion, compact temporal motion bases, and Gaussian-specific participation coefficients, which together define a continuous 4D deformation field. The recovered camera poses, Gaussian attributes, and low-rank motion representation are then jointly refined for dynamic reconstruction and rendering. The resulting structured 4D Gaussian asset further supports non-destructive appearance and geometry editing through 2D pixel-to-3D Gaussian projection without modifying the original reconstruction.}
  \label{fig:test}
\end{figure*}
\section{Related Work}

\subsection{Dynamic Gaussian Scene Reconstruction}
The success of 3D Gaussian Splatting (3DGS)~\cite{kong2025efficient,bae2024per,li2024smilesplat,li2024geogaussian, hu2025learnable} has inspired extensive research on extending explicit Gaussian representations from static scenes to temporally varying environments. Existing dynamic Gaussian reconstruction methods can be broadly divided into canonical deformation-based approaches and explicit spatiotemporal Gaussian representations.

\noindent\textbf{Canonical deformation-based representations.}
A common strategy is to maintain a set of Gaussians in a canonical space and learn a time-conditioned deformation field that maps them to each observed timestamp. Deformable 3D Gaussians (D-3DGS)~\cite{yang2024deformable} predicts time-dependent variations of Gaussian positions, rotations, and scales through a deformation network, together with an annealing-based smoothing strategy for stable temporal interpolation. Similarly, 4DGS~\cite{wu20244d} employs a multi-resolution spatiotemporal encoder and a deformation decoder to model the motion and geometric variations of individual Gaussians efficiently. SC-GS~\cite{huang2024sc} represents scene dynamics using a sparse set of control nodes that drive dense Gaussian primitives, thereby imposing local motion coherence and supporting subsequent motion editing. More recently, MoDec-GS~\cite{kwak2025modec} decomposes scene motion into global and local components and adaptively adjusts temporal intervals to achieve compact modeling of complex dynamics. Despite their rendering efficiency, these methods represent all temporal variations through deformation relative to a canonical scene, which may lead to over-smoothed trajectories or ambiguous deformation estimates under monocular observations.

\noindent\textbf{Explicit spatiotemporal Gaussian representations.}
Another line of research directly parameterizes the temporal evolution of Gaussian primitives. Spacetime Gaussian Feature Splatting~\cite{li2024spacetime} augments Gaussian primitives with temporal opacity, parametric motion, rotation, and neural appearance features to represent static, dynamic, and transient scene content within a unified formulation. ST-4DGS~\cite{li2024st} further improves spatial and temporal consistency by modeling the temporal evolution of Gaussian primitives across adjacent observations. 
%Although these explicit representations reduce the dependence on globally shared deformation networks, their per-Gaussian temporal parameters can increase storage requirements and remain difficult to estimate reliably from sparse monocular observations.
Most existing explicit dynamic Gaussian methods model the temporal evolution of each Gaussian using Gaussian-specific motion parameters or trajectories, allowing each Gaussian to be optimized independently.
% Most existing explicit dynamic Gaussian methods model the temporal evolution of each Gaussian using Gaussian-specific motion parameters or trajectories, allowing the motion of individual primitives to be optimized directly. 
Our method instead represents dynamic motion through a shared global-local low-rank parameterization.

\subsection{COLMAP-free Novel View Synthesis}
Camera intrinsics and extrinsics play a fundamental role in novel view synthesis (NVS), as even slight pose errors can introduce geometric distortions, blurred details, and inconsistent scene structures. Most existing NVS methods obtain camera parameters through offline Structure-from-Motion (SfM), particularly COLMAP~\cite{schonberger2016structure}, prior to scene reconstruction. However, COLMAP relies heavily on reliable feature detection and matching, making it vulnerable to textureless regions, repetitive patterns, motion blur, sparse viewpoints, and dynamic content. Consequently, recent COLMAP-free approaches seek to jointly estimate camera parameters and scene representations or replace traditional SfM initialization with learned geometric priors, improving robustness under challenging capture conditions.

% \noindent\textbf{Joint Camera and Scene Optimization in Static Scenes.}
Early COLMAP-free approaches mainly focused on jointly optimizing camera poses and scene representations under the assumption of a static scene~\cite{hong2024pf3plat, CF-3DGS_cvpr2024,ji2025sfm}. PF3plat~\cite{hong2024pf3plat} introduces a feed-forward 3DGS framework for reconstructing scenes from sparse and unposed images. It exploits pretrained depth and correspondence priors to align pixel-aligned Gaussian primitives and incorporates geometry-aware confidence estimation to suppress unreliable predictions and stabilize pose refinement. 

More recent methods replace conventional SfM pipelines with learned geometric foundation models. InstantSplat~\cite{fan2024instantsplat} and ZeroGS~\cite{chen2024zerogs}, for example, employ DUSt3R~\cite{dust3r_cvpr24} to provide initial point maps, pairwise geometric correspondences, or camera estimates, which substantially accelerate Gaussian initialization and improve optimization stability. 

CF-3DGS~\cite{CF-3DGS_cvpr2024} leverages the explicit geometry of 3D Gaussian Splatting to incrementally estimate camera poses and reconstruct a globally consistent scene from sequential video frames. Its progressive optimization strategy improves robustness to large inter-frame camera motions without requiring COLMAP initialization.
Although these methods avoid explicit dependence on COLMAP, their geometric estimation and reconstruction processes are still predominantly developed under static-scene assumptions. 
\section{Method}
\subsection{Representation Principle and Overview}

Given an unposed multi-view dynamic sequence
$\{I_{v,t}\}_{v=1,t=0}^{V,T-1}$, where $v$ and $t$ denote the view and time indices, respectively, our goal is to reconstruct an explicit time-varying Gaussian scene $\mathcal{G}(t)$ that supports both novel-view rendering and identity-consistent editing. A fundamental challenge in this setting is the pose--deformation ambiguity: the observed image-space variations can be explained by either camera motion or scene deformation. Directly optimizing these two components from the beginning may allow the camera and deformation variables to offset or overcompensate for each other, resulting in inaccurate geometry and an ambiguous motion decomposition.

To mitigate this ambiguity, we adopt a staged camera--deformation optimization strategy. We first estimate the camera parameters under a static-scene assumption while keeping the deformation field temporarily inactive. This stage establishes a geometrically consistent world coordinate system through multi-view photometric and geometric constraints. Once the camera estimates have stabilized, we activate the deformation field and jointly optimize the camera parameters, dynamic motion, and Gaussian attributes. This strategy provides a reliable geometric initialization while allowing the camera and deformation components to be mutually refined during subsequent reconstruction.

\subsection{Pose-Free Canonical Asset Construction}

\paragraph{Gaussian scene representation.}
We represent the scene at time $t$ as the union of static and dynamic Gaussian primitives:
\begin{equation}
    \mathcal{G}(t)
    =
    \mathcal{G}^{s}
    \cup
    \mathcal{G}^{d}(t).
\end{equation}
Each Gaussian $i$ is parameterized by its center $\vect{\mu}_i$, scale $\vect{s}_i$, unit quaternion $\vect{q}_i$, opacity $o_i$, and appearance feature $\vect{f}_i(t)$. Its covariance matrix is given by
\begin{equation}
    \vect{\Sigma}_i
    =
    \vect{R}(\vect{q}_i)
    \,\mathrm{diag}(\vect{s}_i)^2
    \vect{R}(\vect{q}_i)^\top,
\end{equation}
where $\vect{R}(\vect{q}_i)$ denotes the rotation matrix corresponding to $\vect{q}_i$. Static Gaussian centers remain fixed over time, whereas dynamic Gaussian centers are generated by the global--local motion field introduced in the following section.

\paragraph{Camera initialization and joint refinement.}
% Since we have no ground-truth or SfM-derived camera parameters are required. 
To reduce the optimization interference between camera motion and non-rigid deformation, we first perform a camera initialization stage in which the dynamic deformation field is disabled. During this stage, the camera rotations $\vect{R}_{v,t}$, translations $\vect{T}_{v,t}$, and a shared focal length are jointly optimized using photometric and geometric consistency over the static image regions. Dynamic masks exclude independently moving regions from the camera objective, thereby restricting camera estimation to observations consistent with static scene geometry.

The recovered camera parameters align observations from different viewpoints within a common world coordinate system. After the camera estimates have stabilized, the deformation field is activated, and the camera parameters, Gaussian attributes, and dynamic motion field are jointly optimized. This staged initialization reduces the ambiguity between camera motion and scene deformation during early optimization while retaining their capacity for subsequent joint refinement.

\paragraph{Dynamic trajectory lifting.}
After camera warm-up, long-range 2D tracks are lifted into the established world coordinate system. Given a tracked image point $\vect{u}_{i,t}$, its depth $D_t(\vect{u}_{i,t})$, camera intrinsics $\vect{K}$, and the recovered camera parameters, its world-space position is computed as
\begin{equation}
    \vect{y}_{i,t}
    =
    \vect{R}_t^\top
    \left[
        D_t(\vect{u}_{i,t})
        \vect{K}^{-1}
        \bar{\vect{u}}_{i,t}
        -
        \vect{T}_t
    \right],
    \label{eq:lift}
\end{equation}
% where $\bar{\vect{u}}_{i,t}
% =[\vect{u}_{i,t}^{\top},1]^{\top}$ denotes the homogeneous image coordinate. The lifted trajectories provide geometrically aligned dynamic observations for initializing the global motion trend, local residual motion bases, and Gaussian-specific participation coefficients.
$[\vect{u}_{i,t}^{\top},1]^{\top}\in\mathbb{R}^{3}$
is the homogeneous image coordinate. Here, $D_t(\cdot)$ denotes the depth map at time $t$, while $\vect{R}_t$ and $\vect{T}_t$ transform a world-space point into the camera coordinate system. The resulting trajectories provide geometrically aligned motion observations for initializing the global motion trend, local residual motion bases, and Gaussian-specific participation coefficients.

% \subsection{Low-Rank Dynamic Gaussian Field}
\subsection{Global–Local Low-Rank Motion Field}
Let \(x_i^0\in\mathbb{R}^3\) denote the canonical center of the \(i\)-th dynamic Gaussian, and let \(y_{i,t}\in\mathbb{R}^3\) be its lifted trajectory obtained from the warm reconstruction stage. We first normalize the trajectory into displacement coordinates:
\begin{equation}
\Delta_{i,t}=\frac{y_{i,t}-x_i^0}{s},
\end{equation}
where \(s\) is the spatial deformation scale. We separate the global mean motion:
\begin{equation}
\mu(t) = \bar{\Delta}_{t}=\frac{1}{N}\sum_{i=1}^{N}\Delta_{i,t},
\end{equation}
and reshape the centered residual into a trajectory matrix:
\begin{equation}
R_{i,:}=\mathrm{vec}\left(\Delta_{i,1:T}-\bar{\Delta}_{1:T}\right)\in\mathbb{R}^{3T}.
\end{equation}

We then compute a rank-\(r\) SVD:
\begin{equation}
R\approx U_r\Sigma_rV_r^\top.
\end{equation}

The per-Gaussian coefficients are initialized as:

\begin{equation}
\alpha_i=(U_r\Sigma_r)_{i,:},
\end{equation}
and the rows of \(V_r^\top\) are reshaped into shared temporal motion bases \(b_k(t)\in\mathbb{R}^3\). The dynamic center is represented based on Equation~(\ref{eq:postion}).

\begin{figure}[t]
  \centering
  \includegraphics[width=0.48\textwidth] {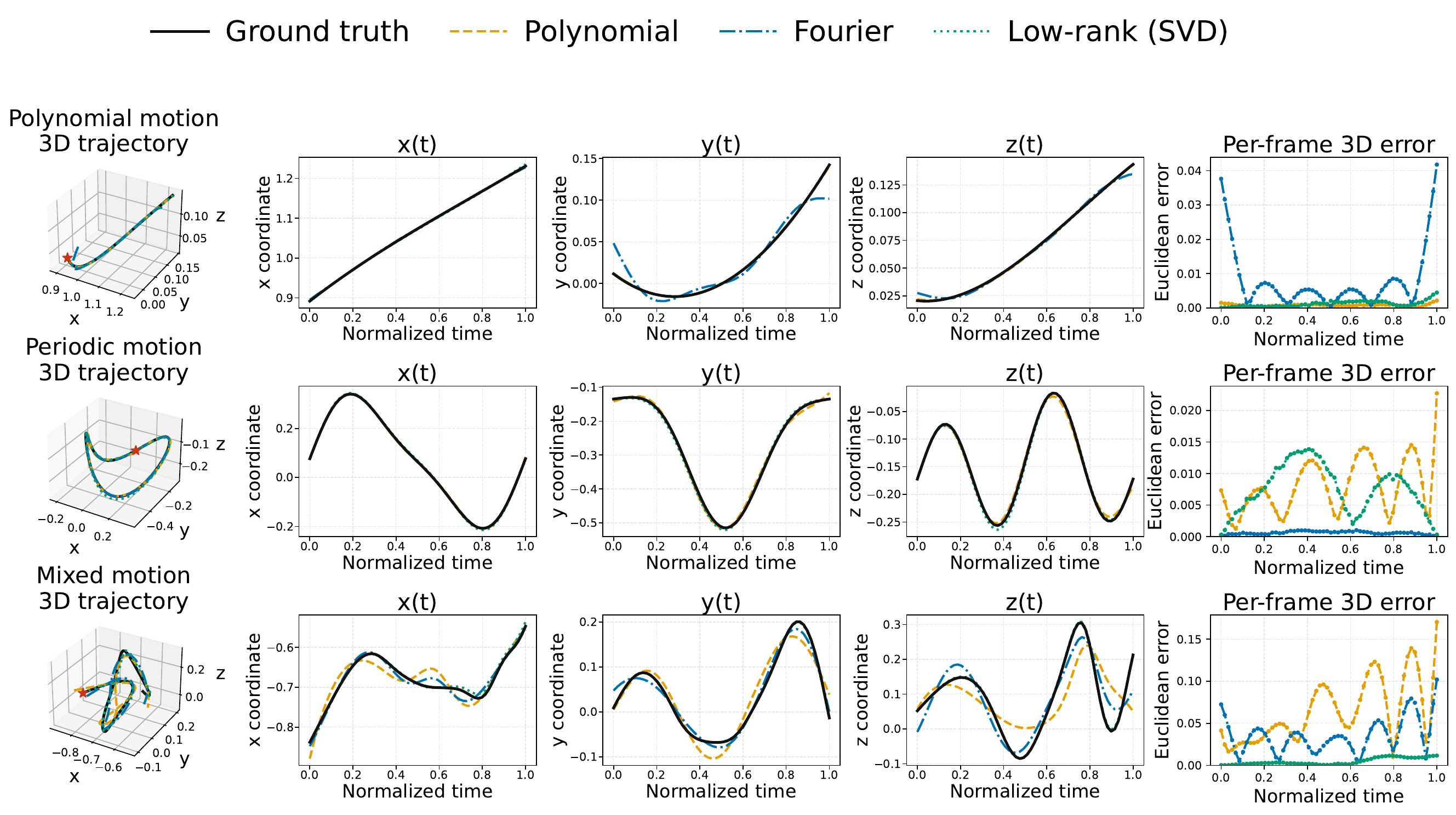}
\caption{ Effect of temporal basis dimension on 3D trajectory fitting.
Polynomial and Fourier representations perform best when the motion
matches their respective functional assumptions. For mixed motion, the
SVD-based low-rank representation consistently achieves lower ADE,
demonstrating its ability to model heterogeneous temporal patterns.}
\label{fig:rank_trajectory_fitting}
\end{figure}

\begin{table}[t]
    \centering
    \caption{
    Mean 3D ADE across different motion regimes. Values are reported in
    units of $10^{-3}$. 
    }
   \label{tab:trajectory_fitting}
    \setlength{\tabcolsep}{7pt}
    \resizebox{\linewidth}{!}{\begin{tabular}{lccc}
        \toprule
        Motion regime
        & Polynomial
        & Fourier
        & Low-rank (SVD) \\
        \midrule
        Polynomial
        & \textbf{0.910}
        & 6.986
        & 1.389 \\
        Periodic
        & 5.170
        & \textbf{0.924}
        & 3.314 \\
        Mixed
        & 44.265
        & 26.462
        & \textbf{8.611} \\
        \bottomrule
    \end{tabular}}
\end{table}

\begin{table*}[h]
\centering
\caption{
Quantitative comparison across scenes on the NVIDIA dataset~\cite{yoon2020dynamic} (PSNR$\uparrow$, LPIPS$\downarrow$).
}
\label{tabel:nvidia-result}
\renewcommand{\arraystretch}{1.2}
\setlength{\tabcolsep}{3.5pt}
\resizebox{\textwidth}{!}{%
\begin{tabular}{c|l|ccccccc|c}
\toprule
 & \multicolumn{1}{c|}{\textbf{Methods}} 
 & Jumping & Skating & Truck & Umbrella & Balloon1 & Balloon2 & Playground & Average \\ 
\midrule

\multirow{18}{*}{\rotatebox{90}{\textbf{SfM preprocessing}}} 
 & DynNeRF (ICCV'21)~\cite{DynNeRF_21iccv}           
 & 24.68 / 0.090 & 32.66 / 0.035 & 28.56 / 0.082 & 23.26 / 0.137 & 22.36 / 0.104 & 27.06 / 0.049 & 24.15 / 0.080 & 26.10 / 0.082 \\
 & MonoNeRF (ICCV'23)~\cite{MonoNeRF_23iccv}         
 & 24.26 / 0.091 & 32.06 / 0.044 & 27.56 / 0.115 & 23.62 / 0.180 & 21.89 / 0.129 & 27.36 / 0.052 & 22.61 / 0.130 & 25.62 / 0.106 \\
 & STGS (CVPR'24)~\cite{li2024spacetime}             
 & 20.82 / 0.187 & 24.80 / 0.109 & 25.01 / 0.103 & 21.88 / 0.195 & 20.36 / 0.196 & 23.12 / 0.124 & 19.23 / 0.151 & 22.17 / 0.152 \\
 & SCGS (CVPR'24)~\cite{huang2024sc}              
 & 15.68 / 0.920 & 14.88 / 0.908 & 23.81 / 0.140 & 21.84 / 0.160 & 20.17 / 0.179 & 21.07 / 0.149 & 20.71 / 0.115 & 19.74 / 0.367 \\
 & D3DGS (CVPR'24)~\cite{yang2024deformable}             
 & 22.02 / 0.266 & 24.06 / 0.227 & 23.04 / 0.247 & 22.67 / 0.192 & 21.22 / 0.202 & 25.86 / 0.118 & 22.30 / 0.111 & 23.02 / 0.195 \\
 & 4DGS (CVPR'24)~\cite{wu20244d}              
 & 22.37 / 0.178 & 26.72 / 0.084 & 25.93 / 0.097 & 22.36 / 0.178 & 21.89 / 0.153 & 24.85 / 0.081 & 21.36 / 0.089 & 23.64 / 0.123 \\
 & SP-GS (ICML'24)~\cite{SP-GS_24icml}             
 & 22.13 / 0.468 & 29.21 / 0.236 & 27.38 / 0.190 & 24.88 / 0.323 & 24.36 / 0.180 & 29.65 / 0.097 & 22.29 / 0.234 & 25.70 / 0.247 \\
 & Casual-FVS (ECCV'24)~\cite{casual-fvs_24eccv}        
 & 23.45 / 0.100 & 29.98 / 0.045 & 25.22 / 0.090 & 23.24 / 0.096 & 23.76 / 0.079 & 24.15 / 0.081 & 22.19 / 0.074 & 24.57 / 0.081 \\
 & Kinematic Fields (ECCV'24)~\cite{kinematic_24eccv}  
 & 23.74 / 0.102 & 31.89 / 0.035 & 28.34 / 0.074 & 25.46 / 0.098 & 23.72 / 0.079 & 26.49 / 0.055 & 24.64 / 0.053 & 26.33 / 0.071 \\
 & E-D3DGS (ECCV'24)~\cite{bae2024per}             
 & 22.39 / 0.180 & 24.62 / 0.137 & 26.85 / 0.081 & 23.60 / 0.145 & 20.87 / 0.161 & 24.39 / 0.073 & 20.79 / 0.124 & 23.36 / 0.129 \\
 & CTNeRF (PR'24)~\cite{ctnerf_24pr}               
 & 24.35 / 0.094 & 33.51 / 0.034 & 28.27 / 0.084 & 23.48 / 0.129 & 22.19 / 0.111 & 26.86 / 0.048 & 24.28 / 0.077 & 26.13 / 0.082 \\
 & D-NPC (Eurographics'25)~\cite{D-NPC_25eurographics}      
 & 24.51 / 0.116 & 30.22 / 0.061 & 28.92 / 0.084 & 24.15 / 0.136 & 22.26 / 0.161 & 25.84 / 0.107 & 23.59 / 0.099 & 25.64 / 0.109 \\
 & Shape-of-Motion (arXiv'24)~\cite{som2024}   
 & 22.74 / 0.128 & 29.12 / 0.048 & 24.63 / 0.126 & 23.79 / 0.089 & 22.74 / 0.120 & 25.83 / 0.072 & 20.61 / 0.130 & 24.21 / 0.102 \\
 & Ex4DGS (NeurIPS'24)~\cite{Ex4DGS}          
 & 18.93 / 0.321 & 21.92 / 0.233 & 19.04 / 0.308 & 19.03 / 0.340 & 14.69 / 0.503 & 16.29 / 0.457 & 14.16 / 0.437 & 17.72 / 0.371 \\
 & DynPoint (NeurIPS'23)~\cite{DynPoint_23nips}        
 & 24.69 / 0.097 & 31.34 / 0.045 & 29.30 / 0.061 & 24.59 / 0.086 & 22.77 / 0.099 & 27.63 / 0.049 & 25.37 / 0.039 & 26.53 / 0.068 \\
 & RoDynRF (CVPR'23)~\cite{RoDynRF}            
 & 25.66 / 0.071 & 28.68 / 0.040 & 29.13 / 0.063 & 24.26 / 0.089 & 22.37 / 0.103 & 26.19 / 0.054 & 24.96 / 0.048 & 25.89 / 0.067 \\
 & MoSca (arXiv'24)~\cite{MoSca}           
 & 25.21 / 0.083 & 32.77 / 0.033 & 28.22 / 0.090 & 24.41 / 0.092 & 23.26 / 0.092 & 28.90 / 0.042 & 23.05 / 0.060 & 26.55 / 0.070 \\

\midrule
\multirow{4}{*}{\rotatebox{90}{\textbf{SfM-Free}}}

& GaussianVideo (ICCV'25)~\cite{bond2025gaussianvideo}
& 20.38 / 0.217
& 23.81 / 0.203
& 21.19 / 0.269
& 23.54 / 0.111
& 19.84 / 0.216
& 22.64 / 0.162
& 20.83 / 0.118
& 21.75 / 0.185 \\

& RoDynRF (CVPR'23)~\cite{RoDynRF}
& 24.27 / 0.100
& 28.71 / 0.046
& \best{28.85} / \second{0.066}
& 23.25 / 0.104
& 21.81 / 0.122
& 25.58 / 0.064
& \best{25.20} / \second{0.052}
& 25.38 / 0.079 \\

& MoSca (arXiv'24)~\cite{MoSca}
& \best{25.16} / \best{0.083}
& \second{32.08} / \second{0.045}
& \second{27.80} / 0.080
& \best{25.49} / \second{0.084}
& \second{23.63} / \second{0.097}
& \second{27.66} / \second{0.055}
& 24.37 / 0.054
& \second{26.60} / \second{0.071} \\

& Ours
& \second{24.59} / \second{0.092}
& \best{34.22} / \best{0.026}
& \best{28.85} / \best{0.041}
& \second{24.86} / \best{0.078}
& \best{24.61} / \best{0.084}
& \best{29.24} / \best{0.040}
& \second{24.81} / \best{0.042}
& \best{27.31} / \best{0.058} \\

\bottomrule

\bottomrule
\end{tabular}
}
\end{table*}

\subsection{Analysis of temporal representations}
Figure~\ref{fig:rank_trajectory_fitting} compares different temporal
representations as the basis dimension increases. When the underlying
motion agrees with a predefined function family, the corresponding
fixed basis performs best: Polynomial achieves the lowest error for
polynomial motion, while Fourier is most effective for periodic motion.
This confirms that neither baseline is inherently disadvantaged.

For mixed motion, however, the SVD-based representation consistently
achieves the lowest ADE across all evaluated basis dimensions.  As shown in Table~\ref{tab:trajectory_fitting}, it reduces ADE by $80.5\%$ and $67.5\%$ relative to Polynomial
and Fourier, respectively. Polynomial tends to oversmooth localized
temporal variations, whereas Fourier requires additional harmonics to
approximate non-periodic and transient motion. In contrast, SVD derives
shared bases directly from the correlated trajectories and therefore
captures heterogeneous temporal patterns using a small basis dimension.
These results support the use of data-adaptive motion bases in our
global--local motion field.

\subsection{Editable 4D Gaussian Asset}
After reconstruction, the model is treated as an explicit editable 4D asset:

\begin{equation}
\mathcal{G}(t)=
\{x_i(t),\Sigma_i(t),q_i(t),o_i,f_i(t)\}_{i=1}^{N}.
\end{equation}

Here \(x_i(t)\) comes from the low-rank motion field, while \(\Sigma_i\), \(q_i\), \(o_i\), and \(f_i\) denote Gaussian scale, rotation, opacity, and appearance features. Editing is implemented as a sidecar edit state rather than a checkpoint modification. This makes all edits reversible and composable.

Given a selected Gaussian subset \(\mathcal{S}\) with soft weights \(w_i\), an edit state contains translation \(d\), rotation \(R_e\), scale factor \(\lambda\), opacity multiplier \(\rho\), optional color \(c\), and optional time-varying motion residual \(m(t)\). A temporal gate \(g(t)\) controls when the edit is active. The effective edit weight is:

\begin{equation}
\omega_i(t)=w_i g(t).
\end{equation}

For selected Gaussians, the edited center is:

\begin{equation}
\tilde{x}_i(t)
=
(1-\omega_i)x_i(t)
+
\omega_i\left[
p+\lambda R_e(x_i(t)-p)+d+m(t)
\right],
\end{equation}

where \(p\) is the edit pivot, either user-specified or computed from the selected Gaussian centers. Scale, rotation, opacity, and appearance are edited similarly:
\begin{equation}
\tilde{s}_i=(1-\omega_i)s_i+\omega_i\lambda s_i,
\end{equation}
\begin{equation}
\tilde{o}_i=(1-\omega_i)o_i+\omega_i\rho o_i,
\end{equation}
\begin{equation}
\widetilde{r}_i(t)
    =%\operatorname{normalize}
    \left[
        \bigl(1-\omega_i(t)\bigr)r_i(t)
        +\omega_i(t)
        \bigl(r_e\otimes r_i(t)\bigr)
    \right].
\end{equation}
% where $\vect{d}$, $\lambda$, and $\rho$ denote translation, isotropic
% scale, and opacity multipliers, while $\vect{m}(t)$ provides an optional
% keyframe-interpolated motion offset. 
For rotation, the edit quaternion is composed with the original Gaussian rotation. For color editing, the selected Gaussian appearance features are interpolated toward the target albedo.
%, with an optional specular-neutralization operation.

\subsection{Non-Destructive Editing and Re-rendering}
The edit layer supports several operations: hiding objects by setting opacity to zero, recoloring, rigid translation, rotation, scaling, inserting duplicated copies, and adding smooth time-varying motion offsets through keyframes. The edited Gaussian tensors are passed directly to the same rasterizer:
% \begin{equation}
% \tilde{I}_t =
% \mathcal{R}\left(
% \{\tilde{x}_i(t),\tilde{\Sigma}_i,\tilde{q}_i,\tilde{o}_i,\tilde{f}_i\}
% \right).
% \end{equation}

% The sidecar layer supports hiding, recoloring, rigid transformation,
% scaling, duplication, and time-varying motion editing. 
\begin{equation}
    \widetilde{I}_{t,\mathcal{C}}
    =
    \mathcal{R}
    \left(
        \widetilde{\mathcal{G}}(t);
        \mathcal{C}
    \right).
\end{equation}
where $\mathcal{C}$ denotes the target camera and $\mathcal{R}$ denotes the unchanged Gaussian rasterizer and RGB decoder.
% Since editing is applied to the same Gaussian primitives used by reconstruction, the edited results remain render-consistent. 
Since editing directly operates on the Gaussian primitives used for reconstruction, rather than on individual image frames, the modified attributes can be naturally integrated into the rendering of the dynamic scene.
Unlike image-space video editing, our method manipulates the underlying 4D Gaussian asset, so edits persist across time and viewpoints.
\section{Experiments}
\label{sec:experiments}

\subsection{Experimental Setup}
\paragraph{Datasets.}
We evaluate our method on the NVIDIA Dynamic Scene
Dataset~\cite{yoon2020dynamic}.% and \textcolor{red}{DAVIS}~\cite{perazzi2016benchmark}. 
The NVIDIA dataset contains real dynamic scenes observed from multiple
viewpoints and is used for quantitative evaluation of pose-free
reconstruction and novel-view synthesis. Following prior work, we use
the standard training and test split without providing precomputed
camera extrinsics during training.
%DAVIS contains challenging monocular videos with non-rigid motion, occlusion, and complex backgrounds. Because synchronized multi-view ground truth is unavailable, we use DAVIS primarily for qualitative reconstruction. 
We report PSNR$\uparrow$, and LPIPS$\downarrow$ for rendering quality.

\paragraph{Implementation.}
We implement our method in PyTorch and employ the pretrained offline CoTracker3 model~\cite{cotracker} to extract long-range 2D point trajectories. For monocular geometric priors, we use UniDepth~\cite{unidepth} to predict metric depth.
% while Depth Anything~\cite{depthanything} provides relative disparity. 
All pretrained models are used solely for offline preprocessing. Training follows a staged optimization strategy that separates pose estimation from deformation learning. After camera warm-up, the recovered camera parameters and depth priors are used to lift the 2D trajectories into world space, thereby initializing the low-rank motion field. We then jointly optimize the camera poses, Gaussian attributes, and dynamic motion parameters using Adam, together with standard Gaussian densification and pruning. All editing operations are performed at rendering time after training, without retraining or modifying the original checkpoint.

\subsection{Comparison with State-of-the-Art Methods}
Table~\ref{tabel:nvidia-result} reports the per-scene novel-view synthesis results on the NVIDIA Dynamic Scene Dataset~\cite{yoon2020dynamic}. We compare our method with both approaches that rely on SfM preprocessing and fully SfM-free methods. Among existing baselines, 
% \textcolor{red}{MoSca achieves the strongest average SfM-free performance, with a PSNR of $26.60$ dB and an LPIPS of $0.071$.} 
In comparison, our method achieves an average PSNR of $\mathbf{\bestpsnr}$ dB and an LPIPS of $\mathbf{\bestlpips}$, improving the two metrics by $\mathbf{0.71}$ dB and $\mathbf{0.013}$, respectively. Notably, our method also surpasses the best SfM-assisted results, i.e., $26.55$ dB in PSNR from MoSca and $0.067$ db in LPIPS from RoDynRF, despite requiring no externally reconstructed camera poses.

At the sfM-Free scene level, our method achieves the best PSNR on $\mathbf{4}$ out of seven scenes and the best LPIPS on $\mathbf{6}$ scenes. The improvements are particularly evident on \textit{Skating} and \textit{Balloon2}, where our method improves PSNR by $\mathbf{2.14}$ and $\mathbf{1.58}$ dB over the strongest competing results. 
These scenes contain pronounced camera motion and non-rigid deformation, under which independently optimizing camera and scene motion can easily cause mutual interference between pose estimation and deformation modeling.
Our method also obtains competitive results on \textit{Jumping}, with only a $\mathbf{0.009}$ dB LPIPS difference from the scene-specific best result. The simultaneous improvements in PSNR and LPIPS indicate that our method improves both pixel-level reconstruction accuracy and perceptual quality. 

\section{Conclusion}
% We presented \method{}, a low-rank 4D Gaussian framework that treats reconstruction and editing as two uses of the same persistent scene representation. Starting from a pose-free canonical scene, \method{} separates a global scene trajectory from shared local motion patterns and persistent Gaussian-specific coordinates. This global--local organization couples related motion without erasing local variation, while topology-consistent identities provide a stable substrate for a non-destructive sidecar interface. Experiments establish a real-time reconstruction operating point on NVIDIA Dynamic Scenes and demonstrate coherent appearance, geometric, structural, and motion edits without retraining. More broadly, \method{} suggests that a dynamic renderer becomes a practical asset when its motion is structurally organized, its scene elements are persistent, and manipulation is expressed as reversible state rather than destructive optimization.
We presented \method{}, a pose-free framework for dynamic Gaussian reconstruction based on a global--local low-rank motion field. To mitigate pose--deformation interference in unposed dynamic videos, our framework adopts a staged optimization strategy that first estimates camera poses under a static-scene assumption and then jointly refines
the camera poses, Gaussian attributes, and scene deformation. By representing Gaussian trajectories using a shared mean motion, a set of temporal motion bases, and Gaussian-specific coefficients, our method captures correlated scene motion while preserving local variations.
Furthermore, the resulting structured 4D Gaussian asset naturally supports non-destructive geometric editing without retraining or modifying the original checkpoint.
Experiments demonstrate the effectiveness of the proposed representation for novel-view synthesis and dynamic motion modeling.

% Future work will investigate hierarchical and object-aware motion bases to better capture scenes containing multiple independently moving objects and complex articulated dynamics.
% % We also plan to extend the current formulation to long and online video sequences with adaptive rank selection and incremental motion-basis updates.
% Incorporating semantic scene understanding could enable more intuitive object-level selection and language-guided editing of reconstructed 4D assets.

\appendix

\bibliography{example_paper}
\bibliographystyle{icml2027}

%%%%%%%%%%%%%%%%%%%%%%%%%%%%%%%%%%%%%%%%%%%%%%%%%%%%%%%%%%%%%%%%%%%%%%%%%%%%%%%
%%%%%%%%%%%%%%%%%%%%%%%%%%%%%%%%%%%%%%%%%%%%%%%%%%%%%%%%%%%%%%%%%%%%%%%%%%%%%%%
% APPENDIX
%%%%%%%%%%%%%%%%%%%%%%%%%%%%%%%%%%%%%%%%%%%%%%%%%%%%%%%%%%%%%%%%%%%%%%%%%%%%%%%
%%%%%%%%%%%%%%%%%%%%%%%%%%%%%%%%%%%%%%%%%%%%%%%%%%%%%%%%%%%%%%%%%%%%%%%%%%%%%%%
\newpage
\appendix
\onecolumn
% \section{You \emph{can} have an appendix here.}

% You can have as much text here as you want. The main body must be at most $8$
% pages long. For the final version, one more page can be added. If you want, you
% can use an appendix like this one.

% The $\mathtt{\backslash onecolumn}$ command above can be kept in place if you
% prefer a one-column appendix, or can be removed if you prefer a two-column
% appendix.  Apart from this possible change, the style (font size, spacing,
% margins, page numbering, etc.) should be kept the same as the main body.
%%%%%%%%%%%%%%%%%%%%%%%%%%%%%%%%%%%%%%%%%%%%%%%%%%%%%%%%%%%%%%%%%%%%%%%%%%%%%%%
%%%%%%%%%%%%%%%%%%%%%%%%%%%%%%%%%%%%%%%%%%%%%%%%%%%%%%%%%%%%%%%%%%%%%%%%%%%%%%%

\end{document}